%% file: main.tex
\pdfoutput=1
\documentclass[10pt,letterpaper]{fairmeta}
\usepackage[utf8]{inputenc}
\usepackage{amsmath,amsfonts,amssymb}
\usepackage{tabularx,float}
\usepackage{algorithm,algpseudocode}

\newcolumntype{Y}{>{\centering\arraybackslash}X}
\newcolumntype{P}[1]{>{\centering\arraybackslash}p{#1}}
\renewcommand{\eqref}[1]{(\ref{#1})}

\floatname{algorithm}{Algorithm}
\algrenewcommand{\algorithmicrequire}{\textbf{Input:}}
\algrenewcommand{\algorithmicensure}{\textbf{Output:}}
\setcitestyle{numbers,square,comma,sort&compress}
\hypersetup{
  pdftitle={Seeing Beyond the Target: Guiding Multimodal Lifelong Navigation with Visual Context},
  pdfauthor={Hongyan Feng, Xuanyu Liu, Miao Pan, Sunlai Chen, Wenqi Zhang, Xuhong Zhang},
  bookmarksnumbered=true,
  pdfdisplaydoctitle=true
}

\setlabdisplayname{OmniAI Group of ZJU ACES Lab}

\title{Seeing Beyond the Target:\\Guiding Multimodal Lifelong Navigation\\with Visual Context}

\author[* 1]{Hongyan Feng}
\author[* 1]{Xuanyu Liu}
\author[1]{Miao Pan}
\author[1]{Sunlai Chen}
\author[1]{Wenqi Zhang}
\author[\dagger 1]{Xuhong Zhang}

\affiliation[1]{School of Software Technology, Zhejiang University\\}
\contribution[*]{Equal contribution}
\contribution[\dagger]{Corresponding author}
\correspondence{\texttt{zhangxuhong@zju.edu.cn}}
\abstract{Multimodal lifelong navigation requires an agent to find successive targets in the same environment by reusing historical observations alongside the current observation. These observations provide spatial-semantic context that can guide search even when the target is not visible. However, retrieving observations through detected objects or room labels can overlook regional context or differences within a room. Relevant observations are then used mainly for target matching or geometric frontier scoring, leaving useful cues untapped for proposing new search locations. Once these candidates are exhausted, relevant but insufficiently observed areas may remain unchecked. We propose TreeNav to use spatial-semantic context throughout retrieval, exploration, and reinspection. Its adaptive Spatial-Semantic Hierarchical Index organizes historical observations by regional spatial context and retrieves representative observations from target-relevant regions. Visual Semantic Frontiers use cues from the retrieved observations and the current observation to propose reachable search locations that supplement geometric frontiers. When no executable candidates remain, Coverage-Aware Active Reinspection combines regional relevance with observation sufficiency to prioritize locations that need further observation. Without task-specific model training, TreeNav achieves a success rate (SR) of 73.14\% and success weighted by path length (SPL) of 50.14\% on the full GOAT-Bench val-unseen split, exceeding the best compared baseline for each metric under the same evaluation protocol by 6.62 and 5.44 percentage points, respectively.}
\date{December 2026}

\begin{document}
\thispagestyle{firstheader}
\maketitle
\pagestyle{plain}

\section{Introduction}
Multimodal lifelong navigation requires an agent to find successive targets specified by object categories, language descriptions, or reference images in the same initially unknown environment~\citep{chang2023goatthing,khanna2024goatbenchbenchmarkmultimodallifelong}. As the agent searches, it accumulates historical observations that can be reused alongside the current observation to locate subsequent targets. These observations remain useful even when the target is not visible: surrounding objects, regional functions, and spatial layout provide spatial-semantic context that can suggest where to search next. However, existing methods do not fully use this context to retrieve relevant historical observations, propose new search locations, or identify areas that need further observation.

\textbf{Retrieving relevant historical observations.} As the number of historical observations grows, the agent needs to find the observations that are most useful for the current target. Existing methods organize these observations around detected objects or room labels and use them as retrieval cues. Object-based retrieval relies on detected categories~\citep{huang2026msgnavunleashingpowermultimodal,yang20253dmem}, but object-level labels often fail to capture the full spatial semantics of the observed environment. Detection errors, including missed and incorrect labels, can further prevent useful observations from being retrieved. Moreover, category labels themselves provide little spatial context: when no label directly matches the target, they offer limited guidance for determining where to search next. Room-based retrieval provides broader context but may overlook differences within a room~[\citenum{werby2024hovsg,werby2026keysg}, \citenum{ge2026evomemnavefficientselfevolvingfinegrained}]. When an office’s workstations, meeting area, and break area share one room label, retrieval cannot readily prioritize observations of the break area when searching for a coffee machine. Effective retrieval therefore requires organizing historical observations at a level that preserves regional spatial context while distinguishing local areas with different functions.

\textbf{Proposing search locations from visual cues.} Even when relevant historical observations are retrieved, their spatial-semantic context may not be fully used to guide further search. Existing methods mainly check these observations for target matches, overlooking useful cues when the target is not visible. For example, a clothes rail can suggest where to search for a robe even if the retrieved observation does not show the robe itself. The current observation is likewise used mainly to score geometric frontiers along boundaries between known free space and unexplored space~\citep{yin2024sgnavonline3dscene,yokoyama2023vlfmvisionlanguagefrontiermaps}. Such scoring can prioritize existing candidates but cannot propose a search location outside that set, even when visual cues suggest that it is worth checking. Using observations effectively therefore requires extracting cues from both retrieved historical observations and the current observation to propose additional search locations.

\textbf{Identifying where further observation is needed.} When no executable search candidates remain, the agent must decide where to look again. Exhausting these candidates does not mean that all target-relevant areas have been sufficiently observed. An agent may have passed near the target without recognizing it because of occlusion, viewing distance, or an unfavorable viewpoint. Revisiting areas based only on target relevance may lead the agent back to well-observed locations while leaving other relevant areas insufficiently observed. Effective reinspection therefore requires combining target relevance with observation sufficiency to prioritize locations where further observation may reveal a missed target.

\begin{figure*}[t]
\centering
\includegraphics[width=\textwidth]{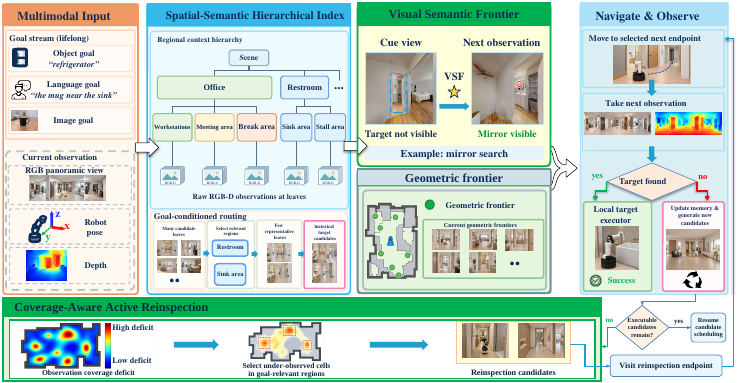}
\caption{TreeNav connects retrieval, exploration, and reinspection through spatial-semantic context. The hierarchy selects relevant regions and representative historical observations. VSF converts visual cues into search candidates, which are scored and ordered for execution. Once candidates are exhausted, active reinspection gathers observations at relevant, insufficiently observed locations. New observations update the index and observation sufficiency map for subsequent retrieval and exploration.}
\label{fig:method-overview}
\end{figure*}

To address these limitations, we propose TreeNav, a framework that uses spatial-semantic context throughout retrieval, exploration, and reinspection (Fig.~\ref{fig:method-overview}). TreeNav adaptively organizes historical observations by regional spatial context, allowing the agent to retrieve observations relevant to the current target. It then uses visual cues from the retrieved observations and the current observation to propose reachable search locations that supplement geometric frontiers. When no executable candidates remain, it combines regional relevance with observation sufficiency to identify locations that need further observation. TreeNav implements these stages through three complementary components and requires no task-specific model training.

\textbf{Adaptive Spatial-Semantic Hierarchical Index} uses a vision-language model to build a hierarchy of historical observations online, rather than assigning them to predefined regional levels. As each new observation arrives, the model examines its regional function, object combinations, and spatial layout to decide whether to add it to an existing region, create a subregion, or establish a new region. The hierarchy’s structure and depth thus adapt to the regional spatial context revealed by accumulating observations. Internal nodes summarize regional context, while leaves retain the original observations. For each target, the index first selects relevant regions, then retrieves representative observations with complementary spatial coverage under a limited inspection budget. This adaptive organization distinguishes functionally different areas within a room and reduces dependence on correct object recognition when observations were recorded.

\textbf{Visual Semantic Frontiers (VSF)} use visual cues from retrieved historical observations and the current observation to propose reachable search locations. A vision-language model identifies target-related objects or spatial structures that suggest where to search, even when the target itself is not visible. For cues tied to a visible object or structure, depth and camera pose locate the cue in the environment, allowing the agent to propose nearby reachable locations for further observation. Cues that indicate a broader region or direction instead guide the selection of existing geometric frontiers. Together, these cues allow retrieved observations to guide further search beyond target matching and enable the current observation to propose search locations beyond geometric frontier scoring.

\textbf{Coverage-Aware Active Reinspection} identifies where to look again when no executable search candidates remain. It first uses the same spatial-semantic hierarchical index to select target-relevant regions, then assesses observation sufficiency within these regions using accumulated depth coverage and viewing distance. Combining regional relevance with observation sufficiency directs the agent toward relevant locations that remain insufficiently observed, while reducing repeated visits to well-observed areas. At each selected location, a new observation updates the index and observation sufficiency map. It may reveal a previously missed target or provide new search candidates that allow exploration to resume.

We evaluate TreeNav on the full GOAT-Bench val-unseen split, comprising 360 episodes and 2,669 subtasks. Without task-specific model training, TreeNav achieves 73.14\% SR and 50.14\% SPL, exceeding the best compared baseline for each metric under the same evaluation protocol by 6.62 and 5.44 percentage points, respectively (Table~\ref{tab:main-results}). These comparisons reflect system-level performance because the methods use different backbones. Controlled experiments with the same backbone and execution settings further show how adaptive regional retrieval, visual cue-based search locations, and coverage-aware reinspection contribute to retrieval quality and navigation performance.
\par
\section{Method}
TreeNav uses spatial-semantic context throughout retrieval, exploration, and reinspection (Fig.~\ref{fig:method-overview}). The regional index retrieves relevant historical observations (Section~\ref{sec:scene-tree-memory}). VSF uses retrieved observations and the current observation to propose target-related search locations that geometric frontiers may miss (Section~\ref{sec:vsf}). Once candidates are exhausted, active reinspection combines relevance and observation sufficiency to revisit locations where the target was most likely missed (Section~\ref{sec:reinspection}). New observations enrich regional memory for later tasks. We first define the task, observations, and observation sufficiency.

\subsection{Task and observations}
The agent receives successive goals $g_1,\ldots,g_K$, each specified by an object category, language description, or reference image, in an initially unknown environment~\citep{khanna2024goatbenchbenchmarkmultimodallifelong}. It navigates using RGB-D observations and an incrementally built occupancy map. At search or verification locations, it records a four-view panorama $\mathcal O_s=(I_s,D_s,\mathbf q_s,\boldsymbol\kappa_s)$, where $s$ identifies the observation. Each record contains images, aligned depth, the acquisition pose, and camera parameters. Let $\mathcal H$ denote all recorded observations available for the current decision, including those from earlier subtasks. The index and observation sufficiency map persist across subtasks.

\phantomsection\label{sec:uncertainty-map}
\paragraph{Observation sufficiency.}
A location can appear on the occupancy map without having been clearly observed. We therefore maintain an observation sufficiency map for each floor, aligned with the navigation map. For an observation set $\mathcal H$, the sufficiency of cell $c$ is
\begin{equation}
\begin{aligned}
C_{\mathcal H}(c)= {} &\max\biggl(\{C_{\mathrm{init}}(c)\}\cup\\
&\left\{1-\frac{d(c,\mathbf q_s)}{d_{\max}}\;\bigm|\;s\in\mathcal H,\ c\in\mathcal V_s\right\}\biggr).
\end{aligned}
\label{eq:coverage-update}
\end{equation}
Here $c$ denotes a spatial cell, $\mathbf x_c$ its center, $\mathcal V_s$ the cells covered by valid depth in observation $s$, and $C_{\mathrm{init}}(c)$ the initial sufficiency. The distance $d(c,\mathbf q_s)$ is the horizontal distance from the acquisition pose to the cell center, and $d_{\max}$ is the valid depth range. Closer observations contribute more, and taking the maximum retains the best observation of each cell. Adding a panorama to $\mathcal H$ updates only the cells it covers. The complement $U_{\mathcal H}(c)=1-C_{\mathcal H}(c)$ measures how much coverage remains lacking.

To select representative observations, we choose the observation subset $\mathcal S$ that maximizes coverage within the image budget. Coverage is measured by $\sum_c C_{\mathcal S}(c)$, the sum of observation sufficiency over spatial cells.

\subsection{Adaptive Spatial-Semantic Hierarchical Index}
\label{sec:scene-tree-memory}
The adaptive Spatial-Semantic Hierarchical Index builds a regional hierarchy online based on differences in visual content across observations. For each goal, it uses regional summaries to select relevant regions, then retrieves representative observations within regional budgets for target matching and cue extraction. Because retrieval relies on regional context, the index does not require every target to be correctly recognized during construction.

\begin{figure*}[t]
\centering
\includegraphics[width=\textwidth]{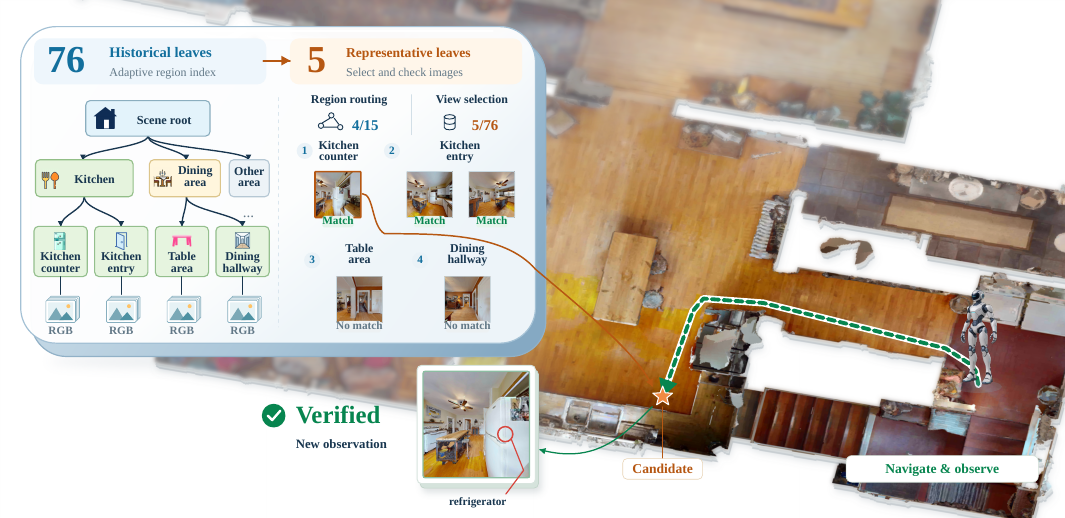}
\caption{Retrieval for a refrigerator goal. The hierarchy selects 5 representative panoramas from 76 historical leaves. The map shows the agent visiting the first candidate and confirming the target in a new on-site observation.}
\label{fig:scene-tree-retrieval-case}
\end{figure*}

\paragraph{Regional organization that grows with observations.}
Memory forms a variable-depth tree $\mathcal T=(\mathcal V_{\mathrm{reg}}\cup\mathcal V_{\mathrm{leaf}},\mathcal E)$ with a scene root and containment edges. Internal regional nodes store summaries (describing area types, salient objects, and spatial relations), spatial centers, and children $\mathcal C_v$; leaves store raw observations $\mathcal O_s$. To determine where a new observation belongs in the tree, we compare it with regions containing nearby historical observations, their ancestor nodes, and the scene root. A vision-language model (VLM) uses regional function, object combinations, and spatial layout to choose among three operations: add the observation as a leaf under a matching region; create a subregion when the observation belongs to an existing region but shows a distinct local context; or create a region under the scene root when no existing region fits. For each new region, the VLM summarizes the visible content of the observation's panorama. The system then updates ancestor summaries and spatial centers (Appendices~\ref{app:scene-tree-growth} and~\ref{app:regional-summary-examples}). Construction is goal-independent. Visual differences determine tree depth, giving distinct local contexts separate retrieval scores and budgets even within one room.

The Spatial-Semantic Hierarchical Index distinguishes contexts around same-category objects and local areas within a room. Routing through these summaries focuses observation selection on relevant contexts and reduces dependence on object recognition during index construction. The retrieved raw observations are then checked for the target.

\paragraph{Goal-conditioned routing.}
Given goal $g$, the VLM compares sibling regions using their labels and summaries, assigning nonnegative scores $z_v(u;g)$ to children $u\in\mathcal C_v$. We normalize these scores within each sibling set and multiply them along each path:
\begin{equation}
\begin{aligned}
\pi(u\mid v,g)&=\frac{z_v(u;g)}{\sum_{w\in\mathcal C_v}z_v(w;g)},
\\
p_{\mathcal T}(u\mid g)&=\prod_{(v\to w)\in\operatorname{path}(u)}\pi(w\mid v,g).
\end{aligned}
\end{equation}
We rank terminal regions containing historical observations by descending $p_{\mathcal T}$, giving $R_1,\ldots,R_n$. We select regions in this order until their cumulative normalized probability reaches $\rho$ or the budget below prevents adding another region.

\paragraph{Regional budgets and complementary views.}
For a total budget $B$ of panorama inspections, rank-based caps determine the maximum number $m_B$ of regions:
\begin{equation}
\begin{gathered}
b_1=3,\quad b_2=b_3=2,\quad b_r=1\ (r\geq4),\\
m_B=\max\left\{m\in\{0,\ldots,n\}:\textstyle\sum_{r=1}^{m}b_r\leq B\right\}.
\end{gathered}
\label{eq:retrieval-budget}
\end{equation}
The highest-ranked region receives up to three panoramas, the next two up to two each, and subsequent regions up to one. The selected prefix of at most $m_B$ regions forms $\widehat{\mathcal R}_g$. This favors highly relevant contexts while reserving inspections for other regions. From each retained region's spatially deduplicated leaves $\mathcal L_r$, we choose the subset with maximum total coverage:

\begin{equation}
\begin{aligned}
\mathcal S_r^\star&=\underset{\substack{\mathcal S\subseteq\mathcal L_r\\1\leq|\mathcal S|\leq b_r}}{\arg\max}\sum_c C_{\mathcal S}(c),\\
\mathcal Q_g&=\bigcup_{R_r\in\widehat{\mathcal R}_g}\mathcal S_r^\star.
\end{aligned}
\label{eq:representative-subset}
\end{equation}
The VLM inspects $\mathcal Q_g$ for both target matches and visual cues. A target match creates a historical target candidate for on-site verification. Visual cues can generate VSF even when the target is not visible (Section~\ref{sec:vsf}). Figure~\ref{fig:scene-tree-retrieval-case} illustrates this retrieval process; Appendix~\ref{app:scene-tree-routing} details the budgets and subset selection.

\begin{figure*}[t]
\centering
\includegraphics[width=\textwidth]{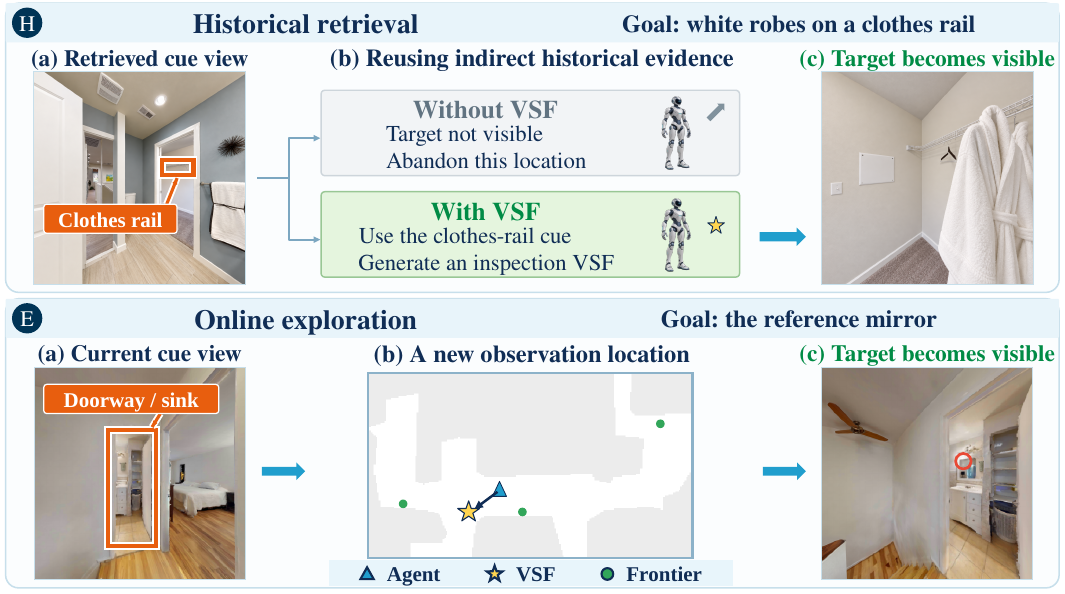}
\caption{VSF from historical observations and the current observation. Top: a comparison of discarding a historical view without a visible target and using its clothes-rail cue to find the robe. Bottom: doorway and sink cues guide closer inspection for a mirror. The map shows VSF alongside geometric frontiers.}
\label{fig:vsf-dual-source-cases}
\end{figure*}

\subsection{Visual Semantic Frontier: from cues to search locations}
\label{sec:vsf}
Visual Semantic Frontiers (VSF) are reachable search locations generated from visual cues. A cue is a visible object or spatial structure related to the target. For example, a clothes rail suggests where to look for a robe even when the robe itself is not visible (Fig.~\ref{fig:vsf-dual-source-cases}). VSF uses these visual cues to add key target-relevant search locations that may be missing from the geometric frontier set. When no cues are found, the system continues to explore geometric frontiers.

\paragraph{Grounding cues into search locations.}
For a point cue $\xi$, the VLM selects a pixel $\mathbf u_\xi$ on the visible object or structure in view $j_\xi$ of source observation $s$. Aligned depth and the recorded camera pose locate the cue in world coordinates:
\begin{equation}
\mathbf z_\xi=\mathbf T(\mathbf q_s,\boldsymbol\kappa_s^{(j_\xi)})\Pi^{-1}\!\left(\mathbf u_\xi,D_s^{(j_\xi)}(\mathbf u_\xi)\right).
\end{equation}
Here $\Pi^{-1}$ back-projects the depth pixel, and $\mathbf T$ maps camera coordinates to world coordinates. The navigation module selects reachable endpoints around $\mathbf z_\xi$. For a directional or regional cue, the system instead selects reachable geometric frontiers aligned with the source view. Writing the currently reachable frontier set as $\mathcal F^{\mathrm{reach}}$, the endpoints are
\begin{equation}
\mathcal X(\xi)=\{\mathbf x_f:f\in\mathcal F^{\mathrm{reach}},\ \operatorname{view}_s(\mathbf x_f)=j_\xi\}.
\end{equation}
Here $\operatorname{view}_s(\mathbf x_f)$ returns the index of the view in observation $s$ whose heading is closest to the horizontal direction from the observation position to $\mathbf x_f$. Point cues can therefore add search locations, while directional cues guide the selection of existing frontiers. Repeated cues referring to the same object or region are merged; Appendix~\ref{app:vsf-construction-details} gives the construction details.

This mechanism lets both retrieved observations and the current observation guide further search. Historical observations remain useful without a target match, and the current observation can direct inspection beyond the geometric frontier set.

\paragraph{Candidate scoring and route scheduling.}
The agent first verifies historical target candidates in order of increasing navigable distance. If no target is confirmed, it starts a search round with the available geometric frontiers and VSF. The VLM jointly assesses their search values, and the planner uses these values and distances between candidates to minimize weighted cumulative arrival distance. The agent executes only the first endpoint, then updates candidates from a new observation and replans. New geometric frontiers wait until the round's original geometric frontiers are exhausted, so they cannot repeatedly postpone pending checks (Appendix~\ref{app:scheduling-metrics}). New VSF join immediately and participate in the next scoring and planning step, allowing newly observed target-relevant cues to guide search. Appendix~\ref{app:search-execution} details visual scoring, route planning, and candidate updates.

\begin{figure*}[t]
\centering
\includegraphics[width=\textwidth]{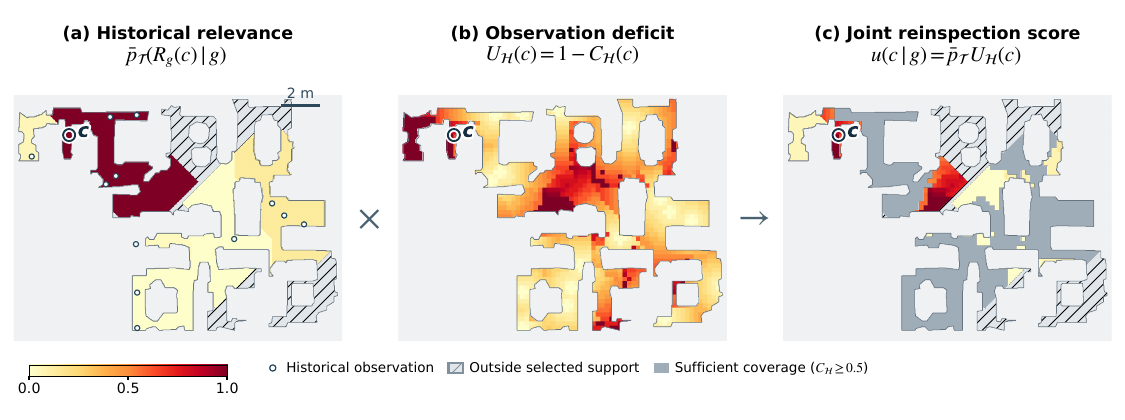}
\caption{Joint selection by regional relevance and observation sufficiency on a real map. Values are relative.}
\label{fig:reinspection-joint-selection}
\end{figure*}

\subsection{Coverage-Aware Active Reinspection}
\label{sec:reinspection}
Reinspection begins when no executable historical target candidates, VSF, or current or pending geometric frontiers remain. However, exhausting the candidates does not imply that all target-relevant regions have been adequately observed. An area may already be mapped as traversable, yet viewing distance or partial occlusion can still hinder target recognition. Coverage-Aware Active Reinspection therefore combines regional relevance with accumulated observation sufficiency to identify where another observation is worthwhile.

\paragraph{Locating target-relevant observation gaps.}
Goal-conditioned routing selects high-scoring terminal regions $\mathcal R_g^{\mathrm{rec}}$. Historical observation positions associate these regions with nearby reachable free cells on the same floor. We retain only associated cells with $C_{\mathcal H}(c)<\tau$ (Fig.~\ref{fig:reinspection-joint-selection}) and score them by relevance and insufficient coverage:
\begin{equation}
\begin{aligned}
u(c\mid g)&=\bar p_{\mathcal T}(R_g(c)\mid g)\,U_{\mathcal H}(c),\\
\bar p_{\mathcal T}(R\mid g)&=\frac{p_{\mathcal T}(R\mid g)}{\max_{R'\in\mathcal R_g^{\mathrm{rec}}}p_{\mathcal T}(R'\mid g)}.
\end{aligned}
\end{equation}
Here $R_g(c)$ is the region associated with cell $c$. At each decision, the system retains high-scoring candidates that are spatially separated, focusing reinspection on relevant locations with insufficient coverage (Appendix~\ref{app:recovery-association}).

\paragraph{Acquiring observations and resuming search.}
The system prioritizes high-scoring reinspection candidates for verification. At each selected location, a new panorama updates the regional index and observation sufficiency map. Detecting the target initiates local approach and stopping verification (Appendix~\ref{app:local-execution}); finding new VSF or geometric frontiers resumes candidate scheduling. If neither occurs, the system regenerates and rescores reinspection candidates using the updated map.
\section{Experiments}
\subsection{Evaluation protocol}
\paragraph{(1) Data and metrics.}
We evaluate on the full GOAT-Bench val-unseen split: 36 scenes, 360 episodes, and 2,669 sequential subtasks~\citep{khanna2024goatbenchbenchmarkmultimodallifelong}. For controlled comparisons, we follow prior reduced protocols~\citep{yang20253dmem,zhang2025reexplore,li2026himm}, using episode 0 from each scene to obtain a fixed diagnostic subset of 36 episodes and 278 subtasks. All TreeNav evaluations use one agent and a 1\,m success threshold, reporting SR and SPL~\citep{anderson2018evaluationembodiednavigationagents}. Appendix~\ref{app:retrieval-protocol} defines retrieval metrics; Appendices~\ref{app:additional-results} and~\ref{app:hm3dv2-objectnav} report goal-modality and ObjectNav results.
\input{tables/main-results}

\paragraph{(2) Implementation and measurement.}
Unless otherwise noted, TreeNav uses Qwen3-VL-8B, and each ablation changes only the component under study (Appendix~\ref{app:configuration}). SR and SPL are computed over all subtasks. Distance statistics are computed over the successful subtasks of each strategy.

\subsection{Overall navigation performance}
TreeNav completes 1,952 of 2,669 subtasks, achieving 73.14\% SR and 50.14\% SPL (Table~\ref{tab:main-results}). It exceeds MSGNav's reported SR by 6.62 percentage points and 3D-Mem's SPL by 5.44 points. These are system-level comparisons, as the methods use different backbones. On the diagnostic subset, TreeNav achieves 81.65\% SR and 58.94\% SPL. Appendix~\ref{app:additional-results} lists published results under reduced protocols and provides results by goal modality.

\input{tables/core-ablations}

\subsection{Can the hierarchy combine retrieval accuracy and efficiency?}
We assess the adaptive index through retrieval accuracy, inspection efficiency, and navigation performance. All offline retrievers receive the same goals and historical panorama pools. Each is allowed up to $B=12$ panorama inspections, except for exhaustive inspection.

\paragraph{(1) Regional context reduces reliance on early object recognition.}
The retrieval baseline is an object-level 3D scene graph inspired by SG-Nav~\citep{yin2024sgnavonline3dscene}. For every evaluated query, at least one historical observation shows the target. Using the scene-graph records, we identify a recognition-error group of queries whose targets were missed or mislabeled during graph construction. Overall Hit@12 is 70.65\% for the graph and 80.60\% for our index; in the recognition-error group, it is 46.67\% and 75.00\%, respectively. Results on the recognition-error group show that regional context can retrieve relevant observations even when early object recognition fails.

\paragraph{(2) Local context focuses limited inspection on relevant regions.}
We use three controls at a fixed budget to examine regional granularity and inspection allocation. Flat retrieval ranks panorama descriptions by goal relevance. Room partitioning uses the occupancy map to divide the environment into rooms, then applies our region-selection and representative-leaf rules. The third control removes regional caps while retaining the tree, summaries, and total budget, allowing a single region to use more inspections (Appendix~\ref{app:retrieval-protocol}).
\input{tables/memory-retrieval}
At matched budgets, regional context improves retrieval of target-relevant observations (Table~\ref{tab:memory-retrieval}). The advantage over room partitioning is larger in large rooms, supporting the value of distinguishing local contexts within a room. Removing regional caps reduces hit rate even though the hierarchy is unchanged. Effective use of the hierarchy therefore also requires distributing the inspection budget across regions.

\paragraph{(3) Overall retrieval efficiency and navigation gains.}
In the full evaluation, the index inspects 5,149 of 29,776 historical leaves. This reduces inspections by 82.7\% while retaining 80.30\% target-evidence recall. Increasing the cap to 17 and 24 raises recall to 83.82\% and 85.68\%, respectively, with diminishing returns (Fig.~\ref{fig:retrieval-budget-recall}; Appendix~\ref{app:retrieval-protocol}).
We next test whether these retrieval improvements translate into better navigation by comparing the adaptive index and the object-level scene graph within the same navigation system. Reinspection is disabled in both groups because it relies on indexed regions. The adaptive index achieves 76.98/54.97 SR/SPL, compared with 70.14/48.36 for the object-level graph. Both retain historical observations; removing historical memory altogether causes the largest drop in SR/SPL (Table~\ref{tab:core-ablations}), underscoring its essential role in later searches. Navigation thus benefits both from retaining observations across subtasks and from using regional context to retrieve information relevant to the current goal.

\subsection{How does VSF turn visual cues into efficient search?}
\paragraph{(1) Semantically generated candidates.}
All groups start from matched initial states and retain the original geometric frontiers. Let $K$ be the number of valid VSF in a given state. We compare adding no candidates with three alternatives that each add $K$: denser samples along frontier boundaries, ordinary reachable points sampled without target semantics, and valid VSF. The added candidates use the same scheduling policy and execution budget; only their locations differ (Appendix~\ref{app:vsf-protocol}).
\input{tables/vsf-controls}
With candidate counts matched, VSF achieves a 28.49\% discovery rate, compared with 14.22\% for denser frontier sampling (Table~\ref{tab:vsf-controls}). On successful subtasks, it also reduces the mean distance to first discovery by 19.27\% relative to reachable-point sampling. These results show that visual cues help propose search locations from which the target is more likely to be found.
\input{tables/vsf-sources}

\paragraph{(2) Historical and current cues.}
Historical observations and the current observation provide complementary search guidance (Table~\ref{tab:vsf-sources}). With on-site verification of historical target candidates unchanged, removing historical VSF lowers SPL by 3.91 points. Retrieved historical observations therefore help guide further search beyond identifying target matches. Removing current-view VSF lowers SPL by 2.08 points, showing the value of using new visual information to supplement geometric-frontier locations. Combining both sources gives the best performance.

\subsection{How do relevance and observation sufficiency improve reinspection?}
\paragraph{(1) Contribution of active reinspection.}
Without active reinspection, 13 additional targets remain unfound and SR drops by 4.68 points (Table~\ref{tab:core-ablations}).

\paragraph{(2) Relevance and sufficiency complement each other.}
From matched states with exhausted candidates, we compare no reinspection with three active strategies: relevance only, sufficiency only, and their combination. Active strategies use identical budgets.
The combined strategy outperforms either factor alone. Relevance-only and sufficiency-only reinspection recover 15.71\% and 7.14\% of triggered subtasks, respectively; their combination raises Recovery SR to 21.43\% (Table~\ref{tab:reinspection-diagnostics}). Among successful recoveries, the combined strategy also has the lowest mean extra distance, 22.81\,m. These results support reinspection of areas that are both target-relevant and insufficiently observed. Appendix~\ref{app:reinspection-metrics} defines the protocol and metrics.
\section{Conclusion}
TreeNav uses spatial-semantic context to guide retrieval, exploration, and reinspection in multimodal lifelong navigation. Its regional index retrieves observations relevant to each goal, making their context available alongside the current observation to propose key search locations beyond geometric frontiers. When candidates are exhausted, the indexed context continues to identify relevant regions, while observation sufficiency directs reinspection toward areas that remain poorly observed. GOAT-Bench results and controlled ablations show improved retrieval quality and navigation. By linking how observations are organized with how they guide further search, TreeNav extends the value of visual experience beyond target recognition, keeping accumulated context useful as goals change and search progresses.
\par
\FloatBarrier

\section*{LLM Usage Statement}
We used OpenAI Codex to assist with writing, editing, translation, and code organization. The authors reviewed the AI-assisted material and take responsibility for the final paper, code, and claims.
\par

\clearpage

\beginappendix
\input{appendix/related_work}
\input{appendix/limitations}
\input{appendix/scene_tree_growth}
\input{appendix/scene_tree_routing}
\input{appendix/vsf_construction_details}
\input{appendix/search_execution}
\input{appendix/opportunity_recovery}
\input{appendix/target_local_execution}
\input{appendix/additional_experiments}
\input{appendix/hm3dv2_objectnav}

\input{appendix/failure_analysis}
\input{appendix/reproducibility}

\end{document}

%% file: tables/main-results.tex
\begin{table*}[t]
\caption{Single-agent results on the full GOAT-Bench val-unseen split: 360 episodes, 2,669 subtasks, and a 1 m success threshold. Baseline results come from the original papers; MSGNav uses its threshold-sweep result. Comparisons are at the system level because backbones differ.}
\label{tab:main-results}
\centering
{\small
\renewcommand{\arraystretch}{1.12}
\setlength{\tabcolsep}{3pt}
\begin{tabularx}{\linewidth}{@{}Xcccc@{}}
\toprule
Method & Backbone / policy & Training & SR $\uparrow$ & SPL $\uparrow$\\
\midrule
SenseAct-NN Monolithic~\citep{khanna2024goatbenchbenchmarkmultimodallifelong} & End-to-end policy & RL &12.3&6.8\\
Modular CLIP on Wheels~\citep{khanna2024goatbenchbenchmarkmultimodallifelong} & Modular pipeline & None &16.1&10.4\\
Modular GOAT~\citep{khanna2024goatbenchbenchmarkmultimodallifelong} & Modular pipeline & None &24.9&17.2\\
SenseAct-NN Skill Chain~\citep{khanna2024goatbenchbenchmarkmultimodallifelong} & Skill-specific policy & RL &29.5&11.3\\
EvoMemNav~\citep{ge2026evomemnavefficientselfevolvingfinegrained} & Qwen3-VL-8B & None &59.6&38.9\\
3D-Mem~\citep{yang20253dmem}& GPT-4o & None &62.9&44.7\\
STEGNav~\citep{chen2026stegnav} & GPT-5.4-mini & None &66.3&39.7\\
MSGNav (1 m)~\citep{huang2026msgnavunleashingpowermultimodal} & GPT-4o & None &66.52&--\\
\textbf{TreeNav (ours)} & Qwen3-VL-8B & None &\textbf{73.14}&\textbf{50.14}\\
\bottomrule
\end{tabularx}}
\end{table*}

%% file: tables/core-ablations.tex
\begin{table}[t]
\caption{Ablations of the main components on the fixed subset of 36 episodes and 278 subtasks. $\Delta$SPL is relative to the full method.}
\label{tab:core-ablations}
\centering
{\small\setlength{\tabcolsep}{3pt}
\renewcommand{\arraystretch}{1.12}
\begin{tabularx}{\linewidth}{@{}lXccc@{}}
\toprule
Variant & Controlled change & SR $\uparrow$ & SPL $\uparrow$ & $\Delta$SPL\\
\midrule
Full method & None &81.65&58.94&--\\
M-none & Disable historical memory &58.63&17.88&$-41.06$\\
C-none & Disable VSF &77.34&53.02&$-5.92$\\
R-no-lowcert & Disable active reinspection &76.98&54.97&$-3.97$\\
\bottomrule
\end{tabularx}}
\end{table}

%% file: tables/memory-retrieval.tex
\begin{table*}[t]
\begin{minipage}[t]{0.52\linewidth}
\vspace{0pt}
\captionof{table}{Historical observation retrieval (\%). The budget is $B=12$, except for exhaustive retrieval, which inspects all views. Ours is the spatial-semantic hierarchical index.}
\label{tab:memory-retrieval}
\centering
{\small
\setlength{\tabcolsep}{1.5pt}
\begin{tabular*}{\linewidth}{@{\extracolsep{\fill}}ccc@{}}
\toprule
Method & \shortstack{Target\\Hit@$B$ $\uparrow$} & \shortstack{Large-room\\Hit@$B$ $\uparrow$}\\
\midrule
Flat retrieval &68.66&58.82\\
Room partitioning &71.14&62.75\\
\shortstack{Ours without\\regional cap} &73.13&66.67\\
Ours &80.60&76.47\\
\midrule
Exhaustive &100.00&100.00\\
\bottomrule
\end{tabular*}\par\smallskip
\raggedright
Hit rates use queries with historical target evidence; large rooms have at least $45\,\mathrm{m}^2$ of navigable area.\par}
\end{minipage}\hfill
\begin{minipage}[t]{0.46\linewidth}
\vspace{0pt}
\centering
\includegraphics[width=0.90\linewidth]{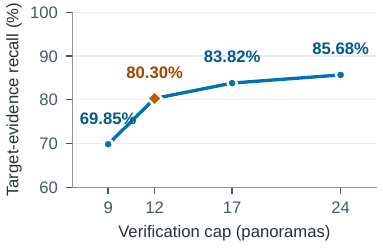}\par
\nointerlineskip
\captionof{figure}{Target-evidence recall on the full evaluation. The \mbox{diamond} marks the default budget ($B=12$). The horizontal axis shows inspection caps; actual counts may be lower.}
\label{fig:retrieval-budget-recall}
\end{minipage}
\end{table*}

%% file: tables/vsf-controls.tex
\begin{table}[tb]
\caption{VSF controls with matched candidate counts. $K$ is the number of valid VSF in each initial state. Discovery rate and SR/SPL are percentages; distance is averaged over successful subtasks (m).}
\label{tab:vsf-controls}
\centering
{\small\renewcommand{\arraystretch}{1.24}\setlength{\tabcolsep}{2pt}
\begin{tabularx}{\linewidth}{@{}>{\raggedright\arraybackslash}Xcccc@{}}
\toprule
Candidate set & \shortstack{Next-view\\discovery\\rate $\uparrow$} & \shortstack{First-discovery\\distance $\downarrow$} & SR $\uparrow$ & SPL $\uparrow$\\
\midrule
Geometric frontiers only &9.37&30.04&76.62&52.79\\
$+K$ Denser frontiers &14.22&26.25&78.78&54.44\\
$+K$ Reachable points &13.66&27.03&78.42&53.88\\
$+K$ VSF &28.49&21.82&81.65&58.94\\
\bottomrule
\end{tabularx}}
\end{table}

%% file: tables/vsf-sources.tex
\begin{table}[!t]
\caption{VSF sources on the fixed diagnostic subset. On-site checks of historical target candidates remain enabled, and candidate execution is unchanged. SR/SPL are percentages.}
\label{tab:vsf-sources}
\centering
{\small\renewcommand{\arraystretch}{1.2}
\begin{tabularx}{\linewidth}{@{}>{\raggedright\arraybackslash}Xcc@{}}
\toprule Visual search setting&SR $\uparrow$&SPL $\uparrow$\\\midrule
No VSF&77.34&53.02\\
Current-view VSF only&77.70&55.03\\
Retrieved VSF only&80.58&56.86\\
Both VSF sources&81.65&58.94\\
\bottomrule
\end{tabularx}}
\end{table}

\begin{table}[!t]
\centering
\input{tables/reinspection-diagnostics}
\end{table}

%% file: tables/reinspection-diagnostics.tex
\caption{Reinspection from matched candidate-exhaustion states. Recovery SR covers all triggered subtasks. Mean extra distance uses successful recoveries and includes travel after candidate search resumes.}
\label{tab:reinspection-diagnostics}
\centering
{\small\renewcommand{\arraystretch}{1.2}\setlength{\tabcolsep}{5pt}
\begin{tabularx}{\linewidth}{@{}>{\raggedright\arraybackslash}Xcc@{}}
\toprule
Reinspection strategy &\shortstack{Mean extra distance (m)\\Successful subtasks $\downarrow$}&\shortstack{Recovery SR\\(\%) $\uparrow$}\\
\midrule
No reinspection&--&0\\
Regional relevance only&28.39&15.71\\
Sufficiency only&30.86&7.14\\
Regional relevance + sufficiency&22.81&21.43\\
\bottomrule
\end{tabularx}}

%% file: appendix/related_work.tex
\section{Related Work}
\paragraph{Multimodal lifelong navigation.}
GOAT and GOAT-Bench study agents that pursue successive goals specified by object categories, language descriptions, or reference images in a shared environment~\citep{chang2023goatthing,khanna2024goatbenchbenchmarkmultimodallifelong}. This setting makes observations from earlier tasks useful for later searches. UniGoal unifies goals and scenes through graph matching, while STEGNav and HIMM develop event-based and episodic--semantic memories for reasoning over accumulated observations~\citep{yin2025unigoal,chen2026stegnav,li2026himm}. TreeNav focuses on how historical and current spatial-semantic context can guide continued search, including when an observation does not directly show the target.

\paragraph{Scene representations and memory retrieval.}
Scene representations determine how an agent stores and queries its observations. Open-vocabulary 3D maps associate visual features with language queries~\citep{huang2023vlmaps,jatavallabhula2023conceptfusion}. Scene graphs encode objects and their relations~\citep{gu2024conceptgraphs,yin2024sgnavonline3dscene}, while hierarchical and task-driven representations organize scene information at different levels of abstraction~\citep{hughes2022hydra,werby2024hovsg,maggio2024clio}. Image-based memories retain visual detail for reasoning about new goals. 3D-Mem stores snapshots of co-visible objects and prefilters them by detected categories~\citep{yang20253dmem}; MSGNav retrieves image-bearing subgraphs through relevant object nodes~\citep{huang2026msgnavunleashingpowermultimodal}; EvoMemNav uses room labels to narrow view retrieval within a room--view--object hierarchy~\citep{ge2026evomemnavefficientselfevolvingfinegrained}. TreeNav makes regional spatial context the basis of an adaptive index. This enables retrieval to distinguish local areas within a room and reduces dependence on object recognition during index construction.

\paragraph{Semantic exploration and search planning.}
Frontier-based exploration directs the agent toward boundaries between known free space and unexplored space~\citep{yamauchi1997frontier}. Semantic navigation prioritizes these candidates using learned exploration potentials~\citep{ramakrishnan2022poni}, commonsense object--room relations~\citep{zhou2023esc}, or visual relevance and scene-graph reasoning~\citep{yokoyama2023vlfmvisionlanguagefrontiermaps,yin2024sgnavonline3dscene}. Other approaches use contextual experience replay and revisable semantic hypotheses to update search decisions as new observations arrive~\citep{zhang2025reexplore,chen2026hypothesisgraphrefinementhypothesisdriven}. OpenFrontier predicts exploration frontiers from images with FrontierNet, then uses a VLM to score their goal relevance~\citep{padillacerdio2026openfrontier}. Its history-augmented variant uses recent keyframes to refine these scores, while exploration-frontier prediction remains independent of the goal. MSGNav also selects observation viewpoints, but addresses the final approach after target localization~\citep{huang2026msgnavunleashingpowermultimodal}. TreeNav uses target-related objects and spatial structures in retrieved historical observations and the current observation to propose VSF before the target is localized. This allows spatial-semantic context to add key search locations beyond geometric frontiers even when the target is not visible.

Visit planning complements candidate generation by accounting for search value and travel cost. WTRP-Searcher minimizes semantically weighted waiting time over viewpoints~\citep{liu2025handleobjectnavigationweighted}, while SSMG-Nav plans visits to semantic candidates associated with topological keypoints~\citep{niu2026ssmgnavenhancinglifelongobject}. TreeNav applies joint visit planning to VSF and geometric frontiers.

\paragraph{Reinspection after candidate exhaustion.}
Search can fail in a mapped area when occlusion, viewpoint, or distance prevents target recognition. FBN continues after frontier exhaustion by navigating to the location with the highest probability of containing the target~\citep{zhang2025fbn}. When no executable search candidates remain, TreeNav combines regional relevance with accumulated observation sufficiency to focus reinspection on target-relevant, insufficiently observed locations.

%% file: appendix/limitations.tex
\section{Limitations and Future Work}
\paragraph{Regional context.}
The spatial-semantic hierarchy relies on distinctive regional context. Its retrieval advantage may be smaller in repetitive layouts or when regional function is only weakly associated with target distribution.

\paragraph{Dynamic environments.}
Our evaluation uses static indoor simulations. If objects move but regional functions remain stable, regional context may offer more persistent search guidance than stored object positions. Testing this possibility requires evaluation in dynamic scenes and mechanisms for refreshing historical observations.

%% file: appendix/scene_tree_growth.tex
\section{Online Construction of the Adaptive Spatial-Semantic Hierarchical Index}
\label{app:scene-tree-growth}
Algorithm~\ref{alg:scene-tree-growth} gives the online construction procedure from Section~\ref{sec:scene-tree-memory}, with $t$ indexing panorama insertions. Observations are deduplicated by acquisition position. If a leaf already exists at that position, the system reuses it and makes its parent the active region. Otherwise, it creates a leaf containing four-view RGB-D images, the pose, and camera parameters. Candidate parents include the root, the parents of the nearest $K=5$ historical leaves, and their ancestors; $\operatorname{Anc}(v)$ includes $v$ itself. The VLM compares the new panorama with these regions without using the current navigation goal. It returns a growth operation $\alpha_t$, parent $p_t$, and new regional label $s_t$.

\paragraph{Regional summaries and spatial updates.}
Regional summaries describe the area's type, salient objects, and spatial relations. \textsc{Merge} attaches an observation to an existing region and retains its summary. When a new region is created, it receives a new summary, and \textsc{RefreshRegionalSummaries} updates the summaries along the ancestor chain. After every insertion, \textsc{RefreshSpatialCenters} updates the affected ancestors to account for the new observation position.

\paragraph{Parent--child types.}
\textsc{LeafCompatible} and \textsc{InternalCompatible} insert grouping nodes when needed so that a parent does not directly contain both regional nodes and observation leaves. These grouping nodes inherit the existing regional information. Nodes whose children are observation leaves are the terminal regions used for retrieval and reinspection.

\begin{algorithm*}[t]
\caption{Online growth of the spatial-semantic hierarchy from one recorded panorama.}
\label{alg:scene-tree-growth}
\small
\begin{algorithmic}[1]
\Require Hierarchy $\mathcal T$ rooted at $r$; panorama $\mathcal O_t=(I_t,D_t,\mathbf q_t,\boldsymbol\kappa_t)$; $K=5$
\Ensure Updated hierarchy $\mathcal T$
\State $\ell^\star\gets\Call{FindLeafAt}{\mathcal T,\mathbf q_t}$
\If{$\ell^\star\neq\emptyset$}
    \State $\mathcal T.\mathrm{activeParent}\gets\operatorname{parent}(\ell^\star)$
    \State \Return $\mathcal T$
\EndIf
\State $\ell_t\gets\Call{MakeLeaf}{I_t,D_t,\mathbf q_t,\boldsymbol\kappa_t}$
\State $\mathcal N_t\gets\Call{KNearestLeaves}{\mathcal T,\mathbf q_t,K}$
\State $\mathcal P_t\gets\operatorname{Unique}\!\left(\{r\}\cup\displaystyle\bigcup_{\ell\in\mathcal N_t}\operatorname{Anc}(\operatorname{parent}(\ell))\right)$
\State $(\alpha_t,p_t,s_t)\gets\Call{VLM-Grow}{I_t,\mathbf q_t,\mathcal N_t,\mathcal P_t}$
\Statex \hspace{\algorithmicindent}$\alpha_t\in\{\textsc{Merge},\textsc{SubFork},\textsc{RootFork}\}$
\If{$\alpha_t=\textsc{Merge}$}
    \State $p_t\gets\Call{ResolveLocalParent}{p_t,\mathcal P_t,\mathcal T.\mathrm{activeParent}}$
    \State $p_t\gets\Call{LeafCompatible}{\mathcal T,p_t}$
    \State \Call{AttachLeaf}{$\mathcal T,p_t,\ell_t$}
\ElsIf{$\alpha_t=\textsc{SubFork}$}
    \State $p_t\gets\Call{ResolveLocalParent}{p_t,\mathcal P_t,\mathcal T.\mathrm{activeParent}}$
    \State $p_t\gets\Call{InternalCompatible}{\mathcal T,p_t}$
    \State $u_t\gets\Call{AddRegion}{\mathcal T,p_t,s_t}$
    \State \Call{AttachLeaf}{$\mathcal T,u_t,\ell_t$}
\Else
    \State $u_t\gets\Call{AddRegion}{\mathcal T,r,s_t}$
    \State \Call{AttachLeaf}{$\mathcal T,u_t,\ell_t$}
\EndIf
\State $p_t\gets\operatorname{parent}(\ell_t)$
\If{$p_t$ has no regional summary}
    \State $h_{p_t}\gets\Call{VLM-RegionSummary}{I_t,s_{p_t}}$ \hfill\(\triangleright\) Regional identity and function
    \State \Call{RefreshRegionalSummaries}{$\mathcal T,p_t$}
\EndIf
\State \Call{RefreshSpatialCenters}{$\mathcal T,p_t$}
\State $\mathcal T.\mathrm{activeParent}\gets p_t$
\State \Call{ValidateTree}{$\mathcal T$}
\State \Return $\mathcal T$
\end{algorithmic}
\end{algorithm*}

\subsection{Examples of recorded regional summaries}
\label{app:regional-summary-examples}
Table~\ref{tab:regional-summary-examples} presents four regional summaries generated during experimental runs, reproduced verbatim in English.

\begin{table*}[t]
\centering
\caption{Examples of regional summaries recorded during experiments.}
\label{tab:regional-summary-examples}
\small
\setlength{\tabcolsep}{5pt}
\renewcommand{\arraystretch}{1.15}
\begin{tabularx}{\linewidth}{@{}>{\raggedright\arraybackslash}p{0.20\linewidth}>{\raggedright\arraybackslash}X@{}}
\toprule
Region & Recorded summary \\
\midrule
\textbf{bedroom} & Bedroom with teal walls and hardwood floors; a bed with white frame and patterned bedding; a long white dresser with a stained-glass lamp; sheer curtains over a window; a ceiling fan; a doorway leading to an adjacent room \\
\addlinespace[6pt]
\textbf{kitchen island area} & Open-plan kitchen and living area with large central island; white cabinetry and stainless appliances; wood-paneled ceiling; large windows and sliding glass door; blue sofa and TV wall in living area \\
\addlinespace[6pt]
\textbf{bathroom hallway} & Narrow bathroom with stone walls; white toilet and vanity with wooden countertop; wall-mounted glass-front cabinet; shower stall with glass door; blue rug on tiled floor; towel rack on left wall; recessed ceiling light \\
\addlinespace[6pt]
\textbf{dining room table area} & Small room with blue walls and wood floors; a table with chairs and a ceiling fan; built-in shelving and closet doors; sheer curtains over windows; white storage cabinet with items on top \\
\bottomrule
\end{tabularx}
\end{table*}

%% file: appendix/scene_tree_routing.tex
\section{Spatial-Semantic Hierarchical Retrieval and Target Matching}
\label{app:scene-tree-routing}
\paragraph{Branch scores.}
Routing compares sibling regions by their relevance to the goal. Given goal $g$, the VLM jointly reads the labels $s_u$ and summaries $h_u$ of regional children $u\in\mathcal C_v$ and returns nonnegative scores $z_v(u;g)$. The scores are normalized within each sibling set, and the resulting branch probabilities are multiplied along each path:
\begin{equation}
\begin{aligned}
\pi(u\mid v,g)&=\frac{z_v(u;g)}{\sum_{w\in\mathcal C_v}z_v(w;g)},
\\
p_{\mathcal T}(u\mid g)&=\prod_{(a\to b)\in\operatorname{path}(u)}\pi(b\mid a,g).
\end{aligned}
\end{equation}
If all valid scores are zero, the branches receive equal probability. Algorithm~\ref{alg:scene-tree-routing} traverses higher-scoring branches first using a stack and computes path probabilities for the terminal regions.

\paragraph{Cumulative-probability region selection.}
We rank terminal regions containing historical observations by $p_{\mathcal T}$ and normalize their probabilities over this set. We retain regions in this order until the cumulative probability reaches $\rho=0.85$ or adding the next region would exceed the total panorama budget $B$. Equation~\eqref{eq:retrieval-budget} assigns caps of three to the highest-ranked region, two to each of the next two, and one to every subsequent region, allowing at most $m_B$ regions.

\paragraph{Coverage of representative subsets.}
For a subset $\mathcal S$ of the regional observation leaves $\mathcal L_r$, we compute $C_{\mathcal S}(c)$ using Equation~\eqref{eq:coverage-update}, with contributions from the selected observations. Taking the maximum at each cell avoids counting overlapping views more than once. We use a 0.25\,m grid and the same $d_{\max}=5\,\mathrm m$ as in Section~\ref{sec:uncertainty-map}. Equation~\eqref{eq:representative-subset} sums $C_{\mathcal S}(c)$ over the grid, so explicit geometric region boundaries are unnecessary.

\paragraph{Regional budgets.}
Each retained region receives the rank-based cap $b_r$ from Equation~\eqref{eq:retrieval-budget}, and its representative subset contains at most $\min(|\mathcal L_r|,b_r)$ panoramas. Actual inspections may be fewer if the region has fewer available leaves or if a smaller subset already attains maximum coverage. Unused slots are not reassigned. The selected subsets $\mathcal S_r^\star$ are used for target matching and cue extraction. Figure~\ref{fig:scene-tree-retrieval-case} illustrates observation selection, and Figure~\ref{fig:retrieval-budget-recall} compares total budgets.

\paragraph{Deterministic subset optimization.}
We solve Equation~\eqref{eq:representative-subset} exhaustively within each retained region, enumerating all nonempty subsets of regional observation leaves with at most $b_r$ members. Ties in coverage favor fewer observations, then the lexicographically smaller tuple of candidate indices. Indices follow the fixed order of the regional observation list. By default, no region contributes more than three panoramas.

\begin{algorithm*}[t]
\caption{Hierarchical routing with regional observation budgets.}
\label{alg:scene-tree-routing}
\small
\begin{algorithmic}[1]
\Require Hierarchy $\mathcal T$ rooted at $r$; goal $g$; historical RGB-D observations
\Statex \textbf{Parameters:} total panorama budget $B=12$; cumulative-probability threshold $\rho=0.85$
\Ensure Representative observation leaves $\mathcal Q$
\State $\mathcal F\gets[(r,1)]$; $\mathcal R\gets\emptyset$; $\mathcal Q\gets\emptyset$
\While{$\mathcal F\neq\emptyset$}
    \State $(v,p_v)\gets\Call{Pop}{\mathcal F}$
    \If{$v$ directly contains observation leaves}
        \State $\mathcal R\gets\mathcal R\cup\{(v,p_v)\}$; \textbf{continue}
    \EndIf
    \If{$\mathcal C_v=\emptyset$}
        \State \textbf{continue}
    \EndIf
    \State $\pi_v\gets\Call{SiblingProbabilities}{g,\{(s_u,h_u):u\in\mathcal C_v\}}$
    \ForAll{$u\in\Call{AscendingOrder}{\mathcal C_v,\pi_v}$}
        \State \Call{Push}{$\mathcal F,(u,p_v\pi_v(u))$}
    \EndFor
\EndWhile
\State $\mathcal R\gets\Call{DescendingOrder}{\mathcal R,p_v}$
\State $n\gets|\mathcal R|$
\State Set $b_r=3$ for rank $1$, $b_r=2$ for ranks $2,3$, and $b_r=1$ thereafter
\State $m_B\gets\max\{m\in\{0,\ldots,n\}:\sum_{r=1}^{m}b_r\leq B\}$
\State Normalize the probabilities in $\mathcal R$ to sum to one
\State $\widehat{\mathcal R}\gets$ leading regions of $\mathcal R$, stopping at cumulative probability $\rho$ or $m_B$ regions
\ForAll{$(v,p_v)$ at rank $r_v$ in $\widehat{\mathcal R}$}
    \State Let $\mathcal L_v$ be the observation leaves available in region $v$
    \State $\mathcal S_v^\star\gets\Call{MaxSufficiencySubset}{\mathcal L_v,\min(|\mathcal L_v|,b_{r_v})}$
    \State $\mathcal Q\gets\mathcal Q\cup\mathcal S_v^\star$
\EndFor
\State \Return $\mathcal Q$
\end{algorithmic}
\end{algorithm*}

%% file: appendix/vsf_construction_details.tex
\section{Visual Semantic Frontier Construction}
\label{app:vsf-construction-details}
Visual Semantic Frontiers (VSF) use visual cues in retrieved historical observations and the current observation to propose search locations. The procedure below grounds these target-related cues in the scene and converts them into reachable inspection endpoints. Both observation sources follow the same rules: each cue is grounded using its source RGB-D observation, camera parameters, and acquisition pose.

\paragraph{Cue identification and grounding.}
When inspecting a four-view panorama for the current target, the VLM returns at most one point-anchor record and one regional-view record. A point anchor specifies the source view and an absolute pixel coordinate on a visible cue. Aligned depth and the recorded camera transform project this pixel into world coordinates. If projection fails, the controller searches a 36-pixel neighborhood for valid depth. If none is available, it generates no point-anchored candidate. A regional-view record instead specifies a direction worth searching. Each reachable geometric frontier is assigned to the source view whose heading has the smallest horizontal angular difference from the source-to-frontier direction. The VLM output and available geometry thus determine which grounding procedure is used.

\paragraph{Endpoint sampling and observation.}
For a point cue $\mathbf z_\xi$, the system samples a horizontal plane at the source-pose height using five radii $\{0.85,\allowbreak1.15,\allowbreak1.45,\allowbreak1.80,\allowbreak2.25\}$\,m and $45^\circ$ angular spacing, producing 40 raw candidates. An expanded setting adds a radius of $2.75$\,m and uses $30^\circ$ spacing, producing 72 candidates. Samples are snapped to navigable space and filtered to remove invalid paths, excessive snapping offsets, and repeated visits. The remaining endpoints are ranked by navigation cost from the source pose, snapping offset, and distance and approach direction relative to the cue. The system retains at most three endpoints, with at least $0.7$\,m of navigable distance between them. On arrival, it records four views at yaw offsets of $0^\circ$, $90^\circ$, $180^\circ$, and $270^\circ$ relative to the acquisition heading. Sampling angles determine endpoint positions, not camera orientation; no additional constraint forces the camera to face toward or away from the cue.

\paragraph{Cue merging and scheduling.}
Each cue group records its source panorama and view identifiers. A regional proposal does not create a separate search opportunity if its source view is already represented by a cue group. Proposals from different observations are associated using floor, anchor or endpoint positions, and navigable distance. Nearby endpoints within a group are also merged, leaving at most three members. At each decision, an active group provides its reachable, untried endpoints as alternatives. The route planner then uses visual scores and navigation distances to select the next search location. Grouping prevents repeated visual cues and neighboring endpoints from creating redundant search candidates.

%% file: appendix/search_execution.tex
\section{Scoring and Route Scheduling for VSF and Geometric Frontiers}
\label{app:search-execution}
This section expands on candidate execution in Section~\ref{sec:vsf}, covering candidate admission, visual scoring, and route planning. Here $t$ indexes navigation decisions.

\subsection{Candidate updates}
The agent first verifies historical target candidates on site, in order of increasing current navigable distance. If none is confirmed, VSF and geometric frontiers guide exploration together. At the start of search round $w$, the agent fixes the current geometric frontier set $\mathcal W^w$. Let $\mathcal W_t^w$ contain its valid, reachable, unvisited members, and let $\mathcal O_t^{\mathrm{VSF}}$ contain executable VSF. The active candidate set is
\begin{equation}
\mathcal A_t=\mathcal W_t^w\cup\mathcal O_t^{\mathrm{VSF}}.
\end{equation}
New geometric frontiers wait until the round's original geometric frontiers are exhausted, while new VSF enter immediately. This preserves pending checks while allowing newly observed visual cues to guide search. Candidate admission follows this rule; joint scoring and route planning determine visit order.

\subsection{Joint visual scoring}
In a single request, the VLM compares geometric frontiers and VSF for the current goal. It assigns scores $w_g\in[0,1]$ on a common scale of relative search value. For image goals, the reference image is also included.

For geometric frontiers, the VLM receives the current four-view panorama and each candidate's direction relative to those views. For candidates retained from earlier observations, it also receives the source views recorded when they were proposed and their corresponding directions. The VLM uses this information to assess the value of geometric exploration and assigns a common score to all geometric candidates. Each candidate nevertheless keeps its own execution state.

For VSF, scoring reuses the visual cues identified during candidate generation. The VLM receives the source image, scene summary, and cue grounding type; point cues also include the anchor location in the source image. It evaluates how the associated object or spatial structure could help locate the target and assigns a score to each cue group. Alternative endpoints within a group share that score. The route planner then combines scores for both candidate types with navigation distances.

\subsection{Weighted cumulative arrival distance}
Alternative endpoints for the same search opportunity form a group. The planner jointly chooses one endpoint per group and a group visit order $\pi$ to minimize
\begin{align}
J(\pi)&=\sum_{i=1}^{n}w_{\pi_i}L_{\pi_i},\\
L_{\pi_i}&=d_{\mathrm{nav}}(\mathbf q,\mathbf x_{\pi_1})+
\sum_{j=2}^{i}d_{\mathrm{nav}}(\mathbf x_{\pi_{j-1}},\mathbf x_{\pi_j}).
\end{align}
Here $n$ is the number of current candidate groups, $\mathbf q$ is the agent's current position, $\mathbf x_g$ is the endpoint selected for group $g$, $w_g$ is its visual score, and $L_g$ is the cumulative navigation distance traveled before reaching it in the planned order. Minimizing this objective favors earlier visits to high-value candidates while accounting for travel between them. Dynamic programming solves small candidate sets exactly; larger sets use insertion and relocation heuristics.

\subsection{Online execution and updates}
The agent visits only the first endpoint in the planned order and records a new panorama. The new observation updates the occupancy map, observation sufficiency map, and search candidates. The system then recomputes visual scores and navigation distances and replans, reusing scores when observations and scoring inputs have not changed. The visit order therefore adapts as the search progresses.

%% file: appendix/opportunity_recovery.tex
\section{Coverage-Aware Active Reinspection Details}
\label{app:opportunity-recovery}
This section details the region association, observation-sufficiency filtering, and execution used in Section~\ref{sec:reinspection}. Reinspection begins only when no executable historical target candidates, VSF, or current or pending geometric frontiers remain.

\phantomsection\label{app:recovery-association}
\paragraph{Updating the observation sufficiency map.}
Sufficiency $C_{\mathcal H}(c)$ incorporates every recorded observation in $\mathcal H$. Each new panorama updates only the cells covered by its valid depth. The map thus preserves the best observation of each location across subtasks.

\paragraph{Target-relevant regions.}
When no executable search candidates remain, the index selects up to $R_{\mathrm{rec}}=6$ terminal regions with the highest $p_{\mathcal T}(R\mid g)$, forming $\mathcal R_g^{\mathrm{rec}}$. Their historical observation positions determine which nearby cells are associated with these regions for reinspection.

\paragraph{Spatial association of cells and regions.}
For a reachable free cell $c$ satisfying $C_{\mathcal H}(c)<\tau$, let $L_{\mathrm{floor}(c)}(R)$ denote region $R$'s historical leaves on the same floor. The distance to the nearest historical observation is
\begin{equation}
\delta(c,R)=\min_{\ell\in L_{\mathrm{floor}(c)}(R)}\|\mathbf x_c-\mathbf x_\ell\|_{XZ}.
\end{equation}
Here $\mathbf x_\ell$ is the acquisition position of observation leaf $\ell$, and $XZ$ denotes the horizontal plane. If a region has no leaves on the cell's floor, the distance is $+\infty$. Regions are associated with the cell if they lie within radius $r$:
\begin{equation}
\mathcal B_g(c)=\{R\in\mathcal R_g^{\mathrm{rec}}:\delta(c,R)\leq r\}.
\end{equation}
The radius equals the maximum valid depth, 5\,m. Only cells with nonempty $\mathcal B_g(c)$ become reinspection candidates.

\paragraph{Overlapping associations.}
If a cell is associated with several regions, we select the region with the highest routing score. Ties favor the region with the nearest historical observation:
\begin{equation}
R_g(c)=\underset{R\in\mathcal B_g(c)}{\arg\max}\ {}_{\mathrm{lex}}\bigl(p_{\mathcal T}(R\mid g),-\delta(c,R)\bigr).
\end{equation}
The lexicographic comparison prioritizes relevance, then distance.

\paragraph{Endpoint selection and execution.}
We normalize routing scores by the largest score among the selected regions:
\begin{equation}
\bar p_{\mathcal T}(R\mid g)=\frac{p_{\mathcal T}(R\mid g)}{\max_{R'\in\mathcal R_g^{\mathrm{rec}}}p_{\mathcal T}(R'\mid g)}.
\end{equation}
Candidate cells receive scores
\begin{equation}
u(c\mid g)=\bar p_{\mathcal T}(R_g(c)\mid g)\,[1-C_{\mathcal H}(c)].
\end{equation}
At each decision, the system uses the current $u(c\mid g)$ scores to select spatially separated candidates and prioritizes high-scoring candidates for verification. A panorama acquired at the selected location updates the regional index and observation sufficiency map. Detecting the target initiates local verification; finding new VSF or geometric frontiers resumes candidate scheduling. Otherwise, the system repeats region association, scoring, and candidate selection using the updated map.

%% file: appendix/target_local_execution.tex
\section{Local Execution after Target Recognition}
\label{app:local-execution}
When a recorded observation clearly shows the target, TreeNav pauses candidate scheduling and localizes it using the images, depth, camera parameters, and agent pose. The system selects reachable nearby viewpoints and approaches incrementally, recording a panorama after each movement to verify the target. It ends the subtask once the stopping condition is met. If new observations no longer support the approach, candidate scheduling resumes. These local viewpoints serve to approach an already recognized target; they are not ranked together with VSF or geometric frontiers.

%% file: appendix/additional_experiments.tex
\section{Additional Results and Controlled Evaluation Protocols}
\label{app:additional-results}
\subsection{Published results and goal modalities}
Table~\ref{tab:subset-results} lists published GOAT-Bench results alongside TreeNav's results on the fixed diagnostic subset of 278 subtasks. Published methods use their reported backbones and protocols, providing system-level comparisons.

\input{tables/subset-results}
Table~\ref{tab:goal-type-results} reports subtask counts, SR, and SPL for object-category, language-description, and reference-image goals. Overall metrics are weighted by subtask count using unrounded modality-specific values. Appendix~\ref{app:vsf-protocol} examines the contributions of current and retrieved observations as VSF sources.

\input{tables/goal-type-results}

\subsection{Hierarchical retrieval: queries and metrics}
\label{app:retrieval-protocol}
\paragraph{Shared query construction.}
All retrievers are evaluated offline on the same goals and historical observations. To collect a reference run, we execute the full TreeNav system once on episode 0 in each of the 36 scenes with seed 0, keeping memory, VSF, candidate scheduling, and active reinspection enabled. At the start of each subtask, after receiving the goal but before taking any action or acquiring new observations, we save the map, hierarchy, and historical panorama pool $H_q$. This pool contains panoramas from earlier subtasks in the same episode. Each nonempty pool and its current goal form a query in $\mathcal Q$, recorded with scene, episode, subtask, timestamp, and panorama identifiers.

\paragraph{Panorama descriptions and flat retrieval.}
All retrievers use Qwen3-VL-8B with greedy decoding and the same image preprocessing as navigation. Each panorama contains four $640\times640$ RGB views. We first generate and cache goal-independent panorama descriptions. Flat retrieval then scores each description independently for relevance to the goal on a 0--100 scale and selects the top $B=12$, breaking ties by panorama identifier.

\paragraph{Room partitioning.}
Room partitioning uses the free space in each floor's occupancy map at query time. We compute distances to obstacles on a 0.05\,m grid and erode free space by 0.60\,m. The remaining connected components become region seeds after components smaller than $1.0\,\mathrm m^2$ are removed. If a free-space component has no seed, we use its cell farthest from obstacles. Regions then expand along shortest paths through the original free space to cover the remaining cells. Panoramas are assigned to regions by acquisition position, and cached descriptions are used to generate regional summaries. This procedure partitions space by geometric separation, leaving an open-plan space as one region.

\paragraph{Regional selection and budget controls.}
Room partitioning and hierarchical retrieval share the total budget $B=12$, cumulative-probability criterion, rank-based caps, and maximum-coverage subset rule from Appendix~\ref{app:scene-tree-routing}. Each retained region receives its rank-based cap before representative observations are selected, and unused slots remain unfilled. The no-regional-cap control retains the same selected regions and total budget. It takes all available observations from each region in descending order of regional relevance, finishing one region before moving to the next, and stops as soon as the total budget $B$ is reached. Exhaustive retrieval inspects every panorama in $H_q$ and serves as an unlimited-budget reference.

\paragraph{Target visibility annotation.}
\label{app:discovery-labels}
Valid targets follow the task specification: category goals accept valid instances of the category, whereas language and image goals require the specified instance. Aligned RGB images and instance masks are resized to the diagnostic model's input dimensions. RGB images retain their aspect ratio, and masks use nearest-neighbor interpolation. A panorama is labeled positive if a valid target occupies at least 0.1\% of any view and at least 64 pixels. Two annotators review every positive and a fixed-seed random sample of 10\% of negatives. They correct instance-matching or rendering errors and resolve disagreements jointly. All methods use the same label for panorama $o$:
\begin{equation}
Y_o=\mathbb I[\text{panorama $o$ satisfies the target visibility criterion}].
\end{equation}
Panoramas showing only related objects or room cues are labeled negative. The same annotation rule is used for historical panoramas and panoramas recorded after candidate execution.

\paragraph{Positives and target hit rate.}
We apply the visibility annotations from Appendix~\ref{app:discovery-labels} to each historical pool. Let $P_q\subseteq H_q$ be the panoramas showing a valid target for the current query, $S_q$ the retrieved panoramas, and $\mathcal Q^+=\{q:P_q\neq\varnothing\}$ the queries with at least one positive panorama. Target hit rate is
\begin{equation}
\operatorname{Hit@}B=\frac{100}{|\mathcal Q^+|}\sum_{q\in\mathcal Q^+}\mathbb I[S_q\cap P_q\neq\varnothing].
\label{eq:hit-at-budget}
\end{equation}
A query is a hit if at least one positive panorama is retrieved; an empty result is a miss. Because the denominator includes only queries with historical target evidence, exhaustive retrieval achieves 100\%. Hit rate measures recall of direct target evidence. The value of visual cues in observations without a visible target is evaluated separately through the VSF source ablations.

\paragraph{Inspections under the full protocol.}
Across all 360 episodes, retrieval considers 29,776 historical leaves and inspects 5,149, reducing inspections by $100\bigl(1-5149/29776\bigr)\approx82.7\%$. Applying Equation~\eqref{eq:hit-at-budget} to positive queries in the full run gives 80.30\% target-evidence recall. The 80.60\% reported in Table~\ref{tab:memory-retrieval} is the same metric computed on the diagnostic subset.

\paragraph{Inspection-budget comparison.}
Figure~\ref{fig:retrieval-budget-recall} compares total budgets $B\in\{9,12,17,24\}$ on the full evaluation, using the rank-based allocation from Appendix~\ref{app:scene-tree-routing}. The corresponding recall values are 69.85\%, 80.30\%, 83.82\%, and 85.68\%. The horizontal axis shows configured caps; actual inspection counts depend on the available regions, leaves, and selected subsets.

\paragraph{Large-room target hit rate.}
This metric evaluates retrieval of target evidence within large rooms. Before retrieval, two annotators delineate and review room boundaries using the complete scene's walls, doorways, and floor-wise traversability maps. Open spaces without doorway separation count as one room; corridors and stairs are excluded. Navigable room area is $A(R)=N_{\mathrm{free}}(R)\,s^2$, with $s=0.05$\,m. Rooms with $A(R)\geq45\,\mathrm m^2$ form the large-room group. Let $P_q^L$ contain positive panoramas acquired in a large room and showing a valid target in that room, and let $\mathcal Q^L=\{q:P_q^L\neq\varnothing\}$. Replacing $P_q,\mathcal Q^+$ with $P_q^L,\mathcal Q^L$ in Eq.~\eqref{eq:hit-at-budget} gives the large-room hit rate. Room annotations are used only to compute offline statistics.

\subsection{VSF: candidate controls and evidence sources}
\label{app:vsf-protocol}
\paragraph{Initial states and candidate generation.}
All groups start with the same goal, panorama, pose, occupancy map, geometric frontiers, hierarchy, current search round, and remaining budget. Only the generation of candidate locations changes. Let $K$ be the number of valid VSF in the initial state. Every group retains the original frontiers and adds either no candidates, $K$ boundary samples, $K$ ordinary reachable points, or $K$ VSF. All groups use identical subsequent search and local verification. The system-level ablation in Table~\ref{tab:core-ablations}, by comparison, disables VSF throughout navigation.

\paragraph{Matched treatment of added candidates.}
In all three $+K$ controls in Table~\ref{tab:vsf-controls}, added candidates follow the VSF ranking, admission, validity-checking, and execution-budget rules. Original geometric frontiers are handled as in the full system. Only the locations of the added candidates differ between controls.

\paragraph{Candidate events and task metrics.}
Let $\mathcal E_m$ contain the candidate executions by method $m$ that produce a recorded panorama. Each panorama receives the label $Y_o$ defined in Appendix~\ref{app:discovery-labels}. The event discovery rate is
\begin{equation}
\operatorname{Discovery}_m=\frac{100}{|\mathcal E_m|}\sum_{o\in\mathcal E_m}Y_o.
\end{equation}
We use only the first panorama recorded after each execution. A subtask can contribute several events; executions that produce no recorded panorama are excluded. SR and SPL are computed over all 278 diagnostic subtasks. First-discovery distance is the accumulated movement from the start of search to the first recorded panorama containing the target. Table~\ref{tab:vsf-controls} reports its mean over successful subtasks.

\paragraph{Current and retrieved sources.}
Source ablations keep the hierarchy and on-site verification of historical target candidates unchanged. They vary only the source of VSF: none, current observations collected during exploration, retrieved historical observations, or both. Table~\ref{tab:vsf-sources} shows that removing historical VSF reduces SR/SPL by 3.96/3.91 percentage points, compared with 1.08/2.08 points when current VSF is removed. With historical target verification unchanged, these differences measure the contribution of visual cues to proposing search locations. The larger loss without historical VSF shows the value of retrieving such cues from historical observations. The gain over historical-only VSF further shows that the current observation provides complementary search guidance.

\subsection{Candidate scheduling}
\label{app:scheduling-metrics}

\paragraph{Scheduling controls.}
The controls in Table~\ref{tab:scheduling-ablations} use the diagnostic subset from Table~\ref{tab:core-ablations}. We compare delaying new geometric frontiers until the current search round ends with adding them immediately, while retaining joint visual scoring and route planning. The joint ablation disables VSF and adds new geometric frontiers immediately. All other settings match the full system.

\input{tables/scheduling-ablations}

\paragraph{Interaction with VSF.}
Let $S_{cw}$ denote SPL, where $c$ controls VSF and $w$ controls whether new geometric frontiers wait until the current round ends; 1 means enabled and 0 means disabled. Their interaction is
\begin{equation}
\Delta_{\mathrm{int}}=S_{11}-S_{10}-S_{01}+S_{00}.
\end{equation}
The four settings give $S_{11}=58.94$, $S_{10}=55.88$, $S_{01}=53.02$, and $S_{00}=54.10$, yielding an interaction of 4.14 SPL points. The positive interaction indicates that delaying new geometric frontiers provides a larger SPL benefit when VSF is enabled.

\subsection{Coverage-Aware Active Reinspection: protocol and metrics}
\label{app:reinspection-metrics}
\paragraph{Matched states and strategies.}
Table~\ref{tab:reinspection-diagnostics} compares three active strategies. Relevance-only reinspection retains regional relevance but removes the observation-sufficiency filter and weight. Sufficiency-only reinspection chooses endpoints using $1-C_{\mathcal H}(c)$. The full method combines regional relevance with observation insufficiency. All three strategies have the same subsequent budget and differ only in how reinspection locations are selected.

\paragraph{Recovery SR and extra distance.}
Let $\mathcal R$ denote the subtasks in the reference run that trigger reinspection. For each subtask, we save the first state in which candidates are exhausted and let each strategy continue independently from that state. Let $\mathcal R_m^+\subseteq\mathcal R$ contain the subtasks subsequently completed by strategy $m$. Recovery SR and mean extra distance among successful recoveries are
\begin{equation}
\begin{aligned}
\operatorname{RecoverySR}_m&=100\frac{|\mathcal R_m^+|}{|\mathcal R|},
\\
\overline{d}_m^{\mathrm{rec}}&=\frac{1}{|\mathcal R_m^+|}\sum_{q\in\mathcal R_m^+}d_{m,q}^{\mathrm{rec}}.
\end{aligned}
\end{equation}
Here $d_{m,q}^{\mathrm{rec}}$ includes all movement from the first reinspection trigger to success, including any subsequent candidate search. Each subtask is counted once, and all strategies receive the same remaining task budget. Individual moves are capped at 20\,m, but cumulative travel can exceed this limit. The no-reinspection strategy stops at the trigger, giving zero Recovery SR; its distance among successful recoveries is undefined because it has none.

\subsection{Experimental configuration}
\label{app:configuration}
Experiments run in Habitat~\citep{savva2019habitat}. Table~\ref{tab:configuration} lists the model, sensor, execution, and evaluation settings. Appendix~\ref{app:scene-tree-routing} gives the retrieval parameters, and Appendix~\ref{app:retrieval-protocol} describes data collection and retrieval controls.

\input{tables/configuration}
Online navigation uses RGB-D observations, acquisition poses, and an incrementally built occupancy map. Simulator instance masks and target ground truth are used for offline annotation and evaluation. Separately recorded navigation meshes are used for visualization.

\paragraph{Index overhead.}
On an NVIDIA RTX A6000, inserting a recorded panorama into the hierarchy takes 2.49\,s on average. Goal-conditioned regional routing takes 4.94\,s.

\subsection{Backbone comparisons}
We evaluate all backbones in Table~\ref{tab:backbone-comparison} on the same 36 episodes and 278 subtasks. Each backbone handles every VLM call: tree construction, regional summarization, routing, target verification, cue extraction, and candidate scoring. Memory starts empty in each episode. Navigation settings, task and inspection budgets, and prompt semantics are identical across configurations; only input formatting follows the requirements of each model interface. SR and SPL include all 278 subtasks.

\input{tables/backbone-comparison}
The results show that TreeNav can use Qwen, InternVL, and GPT backbones under the same navigation settings. SR and SPL vary across these models, indicating that navigation performance remains sensitive to the choice of VLM.

%% file: tables/subset-results.tex
\begin{table}[!htbp]
\caption{Published GOAT-Bench results and TreeNav's results on 278 subtasks. SR and SPL are percentages; published rows retain their reported backbones, protocols, and numerical precision.}
\label{tab:subset-results}
\centering
{\small
\begin{tabular*}{\linewidth}{@{\extracolsep{\fill}}cccc@{}}
\toprule Method&VLM&SR $\uparrow$&SPL $\uparrow$\\\midrule
3D-Mem~\citep{yang20253dmem}&LLaVA-7B&49.6&29.4\\
3D-Mem~\citep{yang20253dmem}&GPT-4o&69.1&48.9\\
ReEXplore~\citep{zhang2025reexplore}&Qwen2.5-VL-7B&53.2&32.6\\
ReEXplore~\citep{zhang2025reexplore}&GPT-4o&59.8&42.5\\
HIMM~\citep{li2026himm}&Qwen2.5-VL-7B&53.9&31.7\\
HIMM~\citep{li2026himm}&GPT-4o&72.8&56.1\\
MetaNav~\citep{li2026metanav}&GPT-4o&71.4&51.8\\
TreeNav (ours)&Qwen3-VL-8B&81.65&58.94\\
\bottomrule
\end{tabular*}}
\end{table}

%% file: tables/goal-type-results.tex
\begin{table}[!htbp]
\caption{Goal-modality breakdown on the full val-unseen protocol. SR and SPL are percentages.}
\label{tab:goal-type-results}
\centering
{\small
\begin{tabular*}{\linewidth}{@{\extracolsep{\fill}}cccc@{}}
\toprule Goal modality&Subtasks&SR $\uparrow$&SPL $\uparrow$\\\midrule
Object category&991&81.43&58.28\\
Language description&856&62.85&42.61\\
Reference image&822&73.84&48.18\\\midrule
Overall&2,669&73.14&50.14\\\bottomrule
\end{tabular*}}
\end{table}

%% file: tables/scheduling-ablations.tex
\begin{table}[!htbp]
\caption{Scheduling ablations on the same 36-episode, 278-subtask subset as Table~\ref{tab:core-ablations}. $\Delta$SPL is relative to the full method.}
\label{tab:scheduling-ablations}
\centering
{\small\setlength{\tabcolsep}{3pt}
\renewcommand{\arraystretch}{1.12}
\begin{tabularx}{\linewidth}{@{}lXccc@{}}
\toprule
Variant & Controlled change & SR $\uparrow$ & SPL $\uparrow$ & $\Delta$SPL\\
\midrule
Full method & None &81.65&58.94&--\\
S-immediate & Add new geometric frontiers immediately; retain visual scoring and route planning &77.70&55.88&$-3.06$\\
C/S-none & Disable VSF and add new geometric frontiers immediately &76.26&54.10&$-4.84$\\
\bottomrule
\end{tabularx}}
\end{table}

%% file: tables/configuration.tex
\begin{table}[!htbp]
\caption{Model, execution, and evaluation configuration.}
\label{tab:configuration}
\centering
{\small\setlength{\tabcolsep}{3pt}
\renewcommand{\arraystretch}{1.08}
\begin{tabularx}{\linewidth}{@{}P{0.33\linewidth}Y@{}}
\toprule Configuration&Setting\\\midrule
VLM&Qwen3-VL-8B\\
Image size and intrinsics&$640\times640$; $f_x=f_y=203.86$, $c_x=c_y=319.05$\\
Temperature; token limit&0, 4096\\
Navigation seed&100\\
Shared collection seed&0\\
Simulator&Habitat-Sim 0.2.3\\
Maximum valid depth (m)&5.00\\
Local approach / stop (m)&1.00\\
Sufficiency threshold $\tau$&0.50 (dimensionless)\\
Reinspection move limit (m)&20.00\\
Visibility threshold and review&Target instance area $\geq0.1\%$ and $\geq64$ pixels; all positives and a random 10\% of negatives manually reviewed\\
\bottomrule
\end{tabularx}}
\end{table}

%% file: tables/backbone-comparison.tex
\noindent\begin{minipage}{\linewidth}
\centering
\small
\captionof{table}{Backbone comparisons on the fixed subset of 36 episodes and 278 subtasks. SR/SPL are percentages. The Qwen3-VL-8B result is repeated from Table~\ref{tab:core-ablations}.}
\label{tab:backbone-comparison}
\begin{tabular}{lcc}
\toprule
Backbone & SR $\uparrow$ & SPL $\uparrow$ \\
\midrule
Qwen3-VL-8B & 81.65 & 58.94 \\
Qwen3-VL-32B-Instruct & 84.89 & 62.31 \\
InternVL3.5-8B & 80.58 & 57.09 \\
GPT-5.6 Luna (max) & \textbf{86.33} & \textbf{64.72} \\
\bottomrule
\end{tabular}
\end{minipage}\par

%% file: appendix/hm3dv2_objectnav.tex
\section{Additional HM3Dv2 ObjectNav Results}
\label{app:hm3dv2-objectnav}
We also evaluate category-level ObjectNav on HM3Dv2 using the Habitat-Matterport 3D Semantics dataset~\citep{yadav2023hm3dsem}. The protocol includes 36 scenes, 1,000 episodes, and six target categories, with a success distance of 1\,m. Each episode has a single category goal, so we report these results separately from the sequential multimodal tasks in GOAT-Bench. TreeNav achieves 72.70\% SR and 34.89\% SPL (Table~\ref{tab:hm3dv2-objectnav}). Published baselines use their reported configurations and provide system-level comparisons.

\input{tables/hm3dv2-objectnav}

%% file: tables/hm3dv2-objectnav.tex
\noindent\begin{minipage}{\linewidth}
    \captionof{table}{HM3Dv2 ObjectNav results. SR and SPL are percentages; bold marks the best value in each column. Published rows retain their original numerical precision.}
    \label{tab:hm3dv2-objectnav}
    \centering
    {\small
    \begin{tabular}{@{}cccc@{}}
        \toprule
        Method & Training-free & SR $\uparrow$ & SPL $\uparrow$ \\
        \midrule
        CompassNav~\citep{li2026compassnav} & No & 61.6 & 27.8 \\
        \midrule
        L3MVN~\citep{yu2023l3mvn} & Yes & 36.3 & 15.7 \\
        VLFM~\citep{yokoyama2023vlfmvisionlanguagefrontiermaps} & Yes & 63.6 & 32.5 \\
        SG-Nav~\citep{yin2024sgnavonline3dscene} & Yes & 49.6 & 25.5 \\
        EvoMemNav~\citep{ge2026evomemnavefficientselfevolvingfinegrained} & Yes & 63.8 & \textbf{39.4} \\
        STEGNav~\citep{chen2026stegnav} & Yes & 69.4 & 28.2 \\
        \midrule
        \textbf{TreeNav (ours)} & Yes & \textbf{72.70} & 34.89 \\
        \bottomrule
    \end{tabular}}
\end{minipage}\par

%% file: appendix/failure_analysis.tex
\section{Failure Analysis}
\input{tables/failure-analysis}
Confusion with similar objects and incorrect rejection of the target account for 31 failures (60.78\%), making target verification the largest source of failure. The remaining cases point to two areas for improvement: stopping control after target discovery and acquiring useful observations during search.

%% file: tables/failure-analysis.tex
\noindent\begin{minipage}{\linewidth}
\centering
\small
\captionof{table}{Failure categories for the default Qwen3-VL-8B configuration on the 278-subtask diagnostic subset. Percentages use all 51 failed subtasks as the denominator.}
\begin{tabularx}{\linewidth}{@{}Xrr@{}}
\toprule
Failure category & Count & Share (\%) \\
\midrule
Similar object mistaken for target & 17 & 33.33 \\
Actual target incorrectly rejected & 14 & 27.45 \\
Target found; stopping distance too large & 7 & 13.73 \\
Target unfound after search exhaustion & 13 & 25.49 \\
\midrule
Total & 51 & 100.00 \\
\bottomrule
\end{tabularx}
\end{minipage}\par

%% file: appendix/reproducibility.tex
\section*{Reproducibility Statement}
The accompanying code package contains core excerpts for the index, VSF construction, candidate scheduling, and active reinspection. The excerpts omit model services, mapping infrastructure, and evaluation runners, so they cannot be executed independently. Appendices~\ref{app:scene-tree-growth}--\ref{app:opportunity-recovery} describe the algorithms, and Appendix~\ref{app:additional-results} specifies the evaluation protocols and configuration. The full code will be released upon acceptance.